\documentclass{article}
\usepackage[preprint]{neurips_2026}
\usepackage[T1]{fontenc}
\usepackage[utf8]{inputenc}
\usepackage{amsmath,amssymb,mathtools}
\usepackage{graphicx}
\usepackage{array,booktabs,longtable}
\usepackage{microtype}

\usepackage{fvextra}
\usepackage{placeins,needspace}
\usepackage{xurl}
\usepackage[hidelinks]{hyperref}
\newlength{\PaperTableWidth}

\newcommand{\PaperNumberTable}[1]{\renewcommand{\thetable}{#1}}
\providecommand{\tightlist}{\setlength{\itemsep}{0pt}\setlength{\parskip}{0pt}}
\DeclareUnicodeCharacter{2212}{\ensuremath{-}}
\DeclareUnicodeCharacter{0394}{\ensuremath{\Delta}}
\DeclareUnicodeCharacter{00D7}{\ensuremath{\times}}
\DeclareUnicodeCharacter{2080}{\textsubscript{0}}
\DeclareUnicodeCharacter{2081}{\textsubscript{1}}
\DeclareUnicodeCharacter{2082}{\textsubscript{2}}
\DeclareUnicodeCharacter{2083}{\textsubscript{3}}
\DeclareUnicodeCharacter{2084}{\textsubscript{4}}
\DeclareUnicodeCharacter{2085}{\textsubscript{5}}
\DeclareUnicodeCharacter{2264}{\ensuremath{\leq}}
\DeclareUnicodeCharacter{2265}{\ensuremath{\geq}}
\DeclareUnicodeCharacter{2192}{\ensuremath{\to}}
\DeclareUnicodeCharacter{2191}{\ensuremath{\uparrow}}
\DeclareUnicodeCharacter{2193}{\ensuremath{\downarrow}}
\DefineVerbatimEnvironment{PaperCode}{Verbatim}{fontsize=\footnotesize,breaklines=true,breakanywhere=true,breaksymbolleft={},xleftmargin=1em}

\title{nanoMaternalPFN: A Family of Efficient Lightweight Tabular Foundation Models for Maternal and Perinatal Health Prediction}
\author{%
  Jeremiah Adepoju\textsuperscript{1} \quad Thanni Adewuyi\textsuperscript{1} \quad Qahhar Okenla\textsuperscript{1} \quad Sandra Oko-Oba\textsuperscript{1} \\
  \textbf{Lily Aimas-Love\textsuperscript{1} \quad Ephraim Usani\textsuperscript{1} \quad Azeemah Bayero\textsuperscript{1} \quad Abiodun Adereni\textsuperscript{1}} \\[0.4em]
  \textsuperscript{1}HelpMum Africa
}

\hypersetup{
  pdftitle={nanoMaternalPFN: A Family of Efficient Lightweight Tabular Foundation Models for Maternal and Perinatal Health Prediction},
  pdfsubject={Research preprint},
  pdfkeywords={tabular foundation models, in-context learning, maternal health, perinatal prediction, synthetic priors}
}

\newif\ifanon\anonfalse
\newcommand{\RepoLink}{\url{https://github.com/HELPMUMCHATBOT/nanoMaternalPFN}}
\begin{document}
\maketitle
\begin{abstract}
Maternal and perinatal prediction in low-resource settings often has few labeled
records to learn from and limited compute to deploy on. We present nanoMaternalPFN, a
family of lightweight tabular foundation models with three configurations of 357K,
830K and 2.75M parameters, pretrained on synthetic tasks and predicting from labeled
context records with frozen weights. We evaluate two Tiny checkpoints, pretrained on a
generic prior and on a 70\% maternal-informed prior mixture, against single-estimator
TabPFN v2 on eight retrospective tasks from seven source cohorts, with 16--64 labeled
records per task. Both Tiny checkpoints had AUROC close to TabPFN v2: \(+0.41\) points
for Tiny Generic (cohort-level 95\% CI \(-3.42\) to \(+4.23\)) and \(-0.05\) points
for Tiny Mix70 (95\% CI \(-2.54\) to \(+2.43\)). TabPFN v2 achieved higher observed
accuracy and lower Brier score and calibration error. On the same x86-64 CPU under
PyTorch, Tiny Generic ran warmed predictions in 6.01\,ms versus 66.38\,ms, reached a
first prediction in 1.20\,s versus 3.22\,s, and used 283\,MiB versus 527\,MiB of peak
memory. Run with ONNX Runtime, with predictions unchanged, it needed 0.34\,s and
121\,MiB from a 1.45\,MB checkpoint. These results support few-label ranking at low
CPU cost, not clinical risk estimation. Code and evaluation evidence: \RepoLink.

\end{abstract}
\section{Introduction}\label{sec:1}

Maternal mortality remains a global health burden \citep{ref-who}.
We study maternal and perinatal prediction when only a small set of labeled records is
available and inference runs on a CPU. Methods for this setting need to make useful
predictions from a few dozen labeled records and run cheaply where care is delivered.

Tabular foundation models offer one route to few-label prediction. Prior-data fitted
networks (PFNs) are pretrained on large numbers of synthetic tabular tasks and predict
from labeled context without updating their weights \citep{ref01,ref02}. TabPFN v2
and its successors perform strongly on small tables
\citep{ref03,ref-tabpfn25}, and TabICL scales in-context
learning to larger tables \citep{ref06}. These models are large, and clinical
evaluations have been mixed: on binary clinical tasks, TabPFN was competitive with tuned
classical models and incurred higher measured runtimes \citep{ref-clinical}, and a
recent preprint questions the calibration of tabular foundation models for clinical risk
\citep{ref-ebrahim}. nanoTabPFN showed that small PFNs can be pretrained
cheaply \citep{ref04}. We ask how much discrimination a compact PFN
retains on maternal and perinatal tasks and what it costs to run on a CPU under a
matched few-label protocol.

We study that question with nanoMaternalPFN, a family of lightweight tabular foundation
models in three sizes: Tiny (357K parameters), Small (830K) and Base (2.75M). We use
``tabular foundation model'' in the PFN sense: a model pretrained on synthetic tasks
that predicts from labeled context without updating its weights. We also investigate
how varying the proportion of maternal-informed synthetic tasks affects discrimination
and probability quality when only a small labeled context is available.

Our main matched evaluation focuses on two Tiny checkpoints, Tiny Generic v2 and Tiny
Mix70 v2, pretrained on a generic prior and on a 70\% maternal-informed mixture. We
compare both against single-estimator TabPFN v2 on a retrospective benchmark of eight
tasks from seven source cohorts: six maternal or perinatal endpoints, one maternal-risk
proxy and one non-maternal control, each with 16--64 labeled context records. We report
paired differences with cohort-level confidence intervals, and we treat the results as
evidence about few-label ranking at low CPU cost, not about clinical risk estimation.

Our contributions are:
\begin{itemize}
  \item \textbf{A lightweight PFN family.} We train nanoMaternalPFN in Tiny, Small and
        Base configurations.
  \item \textbf{A maternal-informed synthetic prior.} We design a maternal-informed
        synthetic prior and evaluate five mixture proportions from 0\% to 100\% under a
        controlled training protocol.
  \item \textbf{Matched predictive performance and CPU cost.} On 471 matched context
        draws, we compare both Tiny checkpoints with TabPFN v2 on discrimination,
        accuracy, Brier score and calibration error. Across 24 matched CPU settings, we
        measure first-prediction time, warmed latency and peak memory under the same
        framework, and verify an ONNX export against the evaluated predictions.
\end{itemize}

\begin{figure*}[t]
\centering
\includegraphics[width=0.96\textwidth]{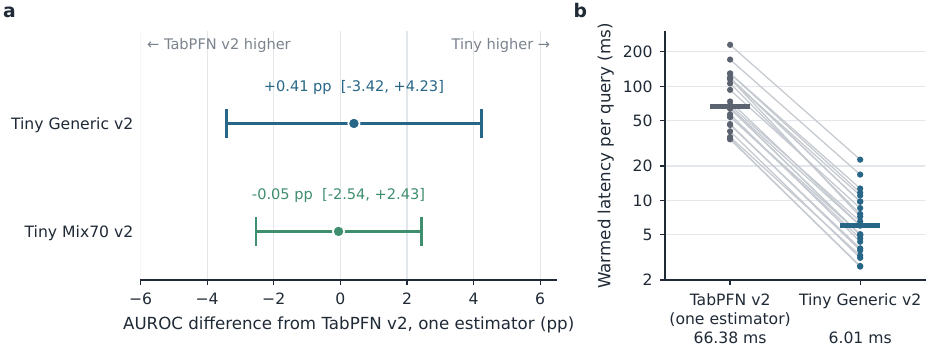}
\caption{Discrimination and inference cost with 16--64 labeled records. (a) Paired
AUROC differences for Tiny Generic v2 and Tiny Mix70 v2 relative to single-estimator
TabPFN v2 on 471 matched context draws. Points give the mean difference across seven
source cohorts and bars give cohort-level 95\% confidence intervals. (b) Warmed
single-query latency under PyTorch for the same TabPFN configuration and Tiny
Generic v2 in each of 24 matched task and budget settings (one CPU thread, one
x86-64 host, log scale). Lines join the two measurements for one setting, and
horizontal bars mark the medians. Tiny Generic took between 0.062 and 0.099 of
TabPFN v2's time in every setting.}
\label{fig:headline}
\end{figure*}

Both Tiny checkpoints had AUROC close to TabPFN v2, which achieved better accuracy and
probability scores. Tiny Generic v2 ran warmed predictions in 6.01\,ms versus 66.38\,ms
under PyTorch, and its ONNX export preserved the predicted labels and reported metrics
(Figure~\ref{fig:headline}).

\section{Related Work}\label{sec:related}

\paragraph{Classical and deep tabular baselines.}
Tree ensembles remain strong baselines for tabular prediction. Random forests
average randomized trees \citep{ref27}, and gradient boosting fits successive
trees to reduce prediction error \citep{ref30}, with XGBoost, LightGBM and
CatBoost as widely used implementations \citep{ref28,ref29,refCatBoost}. Deep
tabular models can be competitive \citep{ref10}, but their advantage over trees
varies across datasets \citep{ref11}, and modest tuning of boosted trees can
matter more than the choice of model family \citep{ref12}. On clinical tables,
TabPFN's performance relative to tuned conventional models varies by outcome
\citep{ref-clinical}.
We report classical comparators tuned within each labeled context from our
development run in Appendix~\ref{app:D-classical}.

\paragraph{Prior-data fitted networks.}
PFNs learn a prediction rule by training on tasks sampled from a prior and
condition on labeled examples at inference with fixed parameters \citep{ref01}.
TabPFN applied this framework to small classification tables, embedding each
record as one token \citep{ref02}. TabPFN v2 introduced cell-level
representations with alternating attention across features and records and
extended the approach to regression \citep{ref03}. TabICL builds fixed-width row
representations before in-context prediction, targeting larger support sets
\citep{ref06}. Pretraining on real tables and fine-tuning in-context learners
offer alternatives to a fixed synthetic prior \citep{ref08,ref09}.

\paragraph{Compact and efficient tabular foundation models.}
nanoTabPFN simplifies the TabPFN v2 architecture and training pipeline, making
pretraining choices easier to study with small models \citep{ref04}. TabSwift
reduces inference cost with a row-token backbone, gated attention, and an
adaptive early-exit mechanism \citep{ref05}. nanoMaternalPFN keeps the
cell-level design of TabPFN v2 and nanoTabPFN at small width. We measure its
discrimination and CPU inference cost against TabPFN v2 under one matched
protocol on maternal and perinatal tasks. A TabSwift run on a separate platform
is summarized in Appendix~\ref{app:D-tabswift}.

\paragraph{Synthetic prior design.}
The synthetic prior determines which feature--outcome relationships a PFN
encounters during pretraining \citep{ref02,ref03}. Mitra showed that the
diversity and distinctiveness of priors in a mixture affect downstream
performance \citep{ref07}. We study one domain-specific version of this choice
by varying the fraction of pretraining tables drawn from a maternal-informed
generator.

\paragraph{Clinical prediction and evaluation.}
Maternal and perinatal prediction models are often weakly validated: among
first-trimester models based on maternal characteristics, fewer than half had
been externally validated and fewer than one-quarter reported calibration
\citep{ref49}, and externally evaluated pre-eclampsia models vary widely in
discrimination \citep{ref50}. Discrimination and calibration can diverge
\citep{ref42}, and the calibration of tabular foundation models for clinical
prediction is still being examined \citep{ref-ebrahim}. TRIPOD+AI and
PROBAST+AI set expectations for reporting and appraising such models
\citep{ref44,ref45}. We report both discrimination and probability quality for
every task and use the source cohort as the unit of uncertainty.

\section{Preliminaries}\label{sec:2}

\textbf{Tabular prediction tasks.} A tabular classification task \(\tau\) is defined by a set of records \(\mathcal D_\tau=\{(x_i,y_i)\}_{i=1}^{T_\tau}\), where \(x_i\) contains \(d\) input attributes and \(y_i\in\{1,\ldots,C_\tau\}\) is the outcome class. In maternal and perinatal prediction, a row represents one observation, the columns contain measurements or characteristics available for prediction, and the target defines the outcome or category specific to that task. From the labeled training records, we select a support set \(\mathcal D_{\mathrm{sup}}=\{(x_i,y_i)\}_{i=1}^{N}\). Given a held-out query \(x_q\), the model estimates a probability for each class. We use \(N\) for the number of labeled support rows and \(n=N+1\) for the total number of rows in a single-query input.

\textbf{Tabular foundation models and in-context learning.} Prior-data fitted networks (PFNs) learn to solve a distribution of supervised tasks during pretraining \citep{ref01}. A \emph{prior} in this setting is a distribution over synthetic tasks. For each sampled task, the pretraining procedure divides its labeled examples into support rows and query rows. The model sees the support labels and the query features and learns to predict the withheld query labels. At inference, the same pretrained parameters \(\theta\) are used for each downstream task, with the labeled context determining the prediction:

\[
\widehat{\boldsymbol p}_q
=f_\theta(\mathcal D_{\mathrm{sup}},x_q),
\qquad
\widehat p_{q,c}
=p_\theta(y_q=c\mid \mathcal D_{\mathrm{sup}},x_q).
\]

TabPFN applies this procedure to tabular classification \citep{ref02}. In nanoMaternalPFN, changing the synthetic prior changes the tasks the model sees during pretraining. Changing the labeled context changes the information available at inference while the model weights remain frozen.

\begin{figure}[!htbp]
\centering
\includegraphics[width=\linewidth,height=0.64\textheight,keepaspectratio]{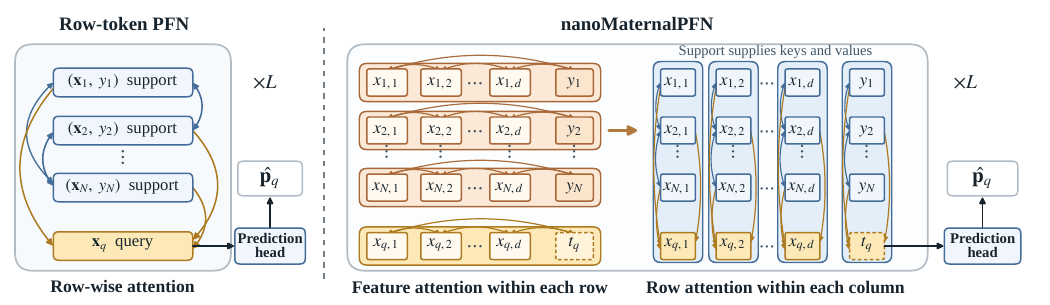}
\caption{\textbf{Attention patterns for tabular in-context learning.} \textbf{Left:} A row-token PFN embeds each labeled support record as one token. Support tokens attend to one another, and the query token attends to the support tokens. \textbf{Right:} nanoMaternalPFN first mixes feature and target cells within each row, then attends across records within each column using keys and values from the labeled support rows. The prediction head reads the query target cell \(t_q\) to produce class probabilities.}\label{fig:2}
\end{figure}

\textbf{Attention cost.} Following \citet{ref16}, scaled dot-product attention for one head takes the form

\[
\operatorname{Attn}(Q,K,V)
=\operatorname{softmax}\!\left(\frac{QK^\top}{\sqrt{d_h}}\right)V,
\tag{1}
\]

where \(Q\), \(K\), and \(V\) are the query, key, and value matrices, and \(d_h\) is the dimension of a head. The softmax is taken over keys for each query. With \(h\) heads and model width \(D=h d_h\), the cost of computing the scores and aggregating the values for \(S_q\) query positions and \(S_k\) key positions is

\[
O(hS_qS_kd_h)=O(S_qS_kD).
\tag{2}
\]

For dense self-attention over a sequence of length \(S\), this becomes \(O(S^2D)\). These expressions count the attention operations. Linear projections, feed-forward layers, and implementation overhead also contribute to measured latency.

\textbf{PFNs with row-wise attention.} The original TabPFN embeds an entire record as one token, combining the feature representation with a label representation for each support row. This yields \(H^{(0)}\in\mathbb R^{n\times D}\). A stack of \(L\) transformer layers updates the row representations:

\[
H^{(\ell+1)}=\operatorname{TF}_{\ell}\!\left(H^{(\ell)}\right),
\qquad \ell=0,\ldots,L-1.
\tag{3}
\]

The prediction head reads the final query-row representation. In the original TabPFN attention pattern, the \(N\) support tokens attend to one another and the query attends to the support tokens. For one query, \(n=N+1\), which gives \(N^2+N\) query--key pairs per head per layer. The resulting attention cost is \(O(nN D)\) per layer, or \(O(LnN D)\) over the stack. TabSwift also uses a row-token backbone \citep{ref05}.

\textbf{Alternating attention across rows and features.} TabPFN v2 uses separate attention operations along the two axes of a table, a design also used in nanoTabPFN \citep{ref03,ref04}. In nanoMaternalPFN, we represent the input as an \(n\times m\) grid of cell embeddings, where \(m=d+1\) includes the target column. The support target cells encode the observed labels, and the query target cell contains no observed label. Feature attention operates independently within each row, allowing attributes in the same record to interact. Row attention then operates independently within each column, using the \(N\) support rows as keys and values. The final query target embedding is passed to the classifier.

Feature attention processes \(n\) sequences of length \(m\). Row attention processes \(m\) sets of \(n\) query positions against \(N\) support positions. The corresponding per-block attention cost is

\[
\underbrace{O(nm^2D)}_{\text{feature attention}}
+
\underbrace{O(mnN D)}_{\text{row attention}}.
\tag{4}
\]

The first term grows quadratically with the number of columns. The second grows quadratically with context size when scoring a single query, since \(n=N+1\). This gives two reasons why the cost of a cell-token model can vary across tables. Section\nobreakspace{}\ref{sec:3} describes the nanoMaternalPFN architecture, and Section\nobreakspace{}\ref{sec:4} measures inference latency across task and context settings.

\section{nanoMaternalPFN}\label{sec:3}

\textbf{nanoMaternalPFN} is a family of compact prior-data fitted networks for maternal and perinatal classification. It uses the cell-level transformer design introduced in TabPFN v2 and simplified in nanoTabPFN, with separate attention across features and across records \citep{ref03,ref04}. The family shares a missingness-aware input encoder and defines Tiny, Small, and Base sizes (Table~\ref{tab:family}). The main evaluation uses Tiny. Base is a larger configuration from our development runs, and Small was trained in a separate pilot (Appendix~\ref{app:small-pilot}). We make no claim about how performance changes with size. Pretraining uses either a generic synthetic prior or a mixture that includes maternal-informed tasks. At inference, each standalone checkpoint predicts from a labeled support set with its parameters held fixed.

Figure~\ref{fig:overview} shows how a table becomes a prediction, and
Figure~\ref{fig:block} in Appendix~\ref{app:B-block} expands one backbone block.

\begin{figure*}[t]
\centering
\includegraphics[width=0.96\textwidth]{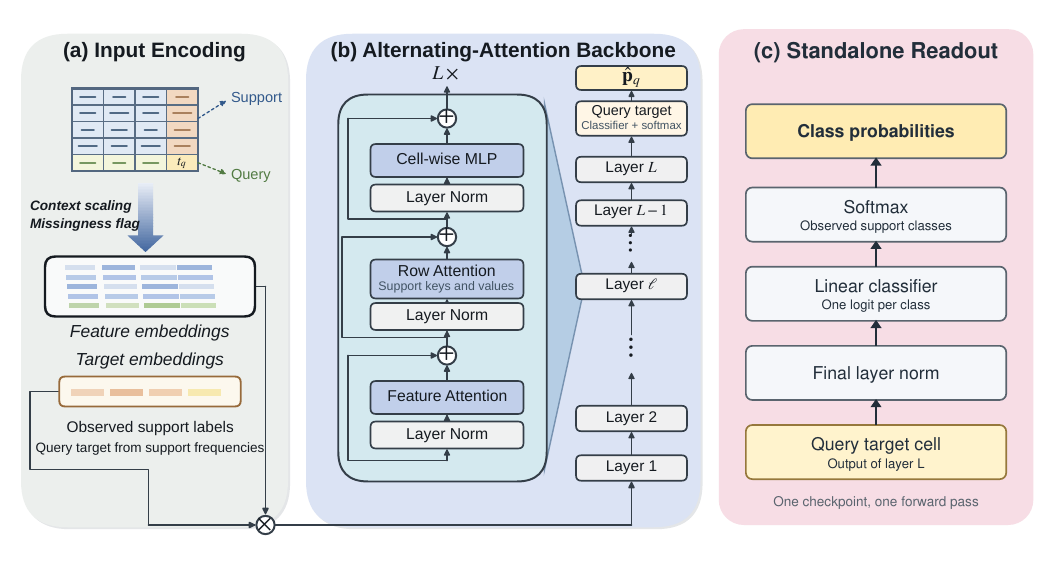}
\caption{Overview of nanoMaternalPFN. (a) Feature cells are scaled with context
statistics and carry a missingness flag; the target column holds observed support
labels and a query placeholder. (b) A stack of \(L\) alternating-attention blocks,
expanded in Figure~\ref{fig:block} (Appendix~\ref{app:B-block}). (c) The standalone readout used by every reported
checkpoint: the query target cell passes through a final layer norm and a linear
classifier, and a softmax over the classes observed in the support set gives the
class probabilities.}
\label{fig:overview}
\end{figure*}

\subsection{Model Architecture}\label{sec:3.1}

nanoMaternalPFN represents a table as a grid of feature and target embeddings. Its backbone follows the two-axis attention design of TabPFN v2 and nanoTabPFN \citep{ref03,ref04}. Within a block, feature attention mixes information across columns in each record, and row attention propagates information from labeled support records. This design is shared by the standard Tiny, Small, and Base configurations.

\textbf{Context-based feature encoding.} Let \(N\) be the number of labeled support rows, \(n\) the total number of support and query rows, and \(m=d+1\) the number of columns, including the target. For feature \(j\), let \(\mathcal O_j\) be the set of support rows in which that feature is observed and \(a_j=\max(1,|\mathcal O_j|)\). The standard encoder computes

\[
\begin{aligned}
\mu_j&=\frac{1}{a_j}\sum_{i\in\mathcal O_j}x_{ij},\\
s_j&=\sqrt{\frac{1}{a_j}\sum_{i\in\mathcal O_j}(x_{ij}-\mu_j)^2+10^{-6}}.
\end{aligned}
\tag{5}
\]

It applies these support-derived statistics to both support and query rows. Observed values are standardized and clipped to \([-10,10]\). Missing values are set to zero in the normalized channel and marked explicitly in the second channel. Writing \(b_{ij}\) for that indicator, the linear feature embedding is

\[
\begin{aligned}
u_{ij}&=
\begin{cases}
\operatorname{clip}\!\left((x_{ij}-\mu_j)/s_j,-10,10\right), & b_{ij}=0,\\
0, & b_{ij}=1,
\end{cases}\\
H^{(0)}_{ij}&=W_x[u_{ij},b_{ij}]^\top+\boldsymbol b_x .
\end{aligned}
\tag{6}
\]

For a feature unobserved across the support set, standard scaling uses center 0 and scale \(10^{-3}\). An observed query value is still scaled and clipped, and its missingness indicator remains zero. The same projection is used for every feature. The indicator distinguishes a missing value from an observed value whose standardized value is zero.

\textbf{Target encoding.} The target encoder projects one-hot labels for support rows. Each query target cell receives the empirical class distribution of the labeled support set through the same projection. With \(\boldsymbol e_{y_i}\) denoting the one-hot encoding of class \(y_i\), the input to the target projection is

\[
r_i=
\begin{cases}
\boldsymbol e_{y_i}, & i\leq N,\\[2pt]
\displaystyle\frac{1}{N}\sum_{k=1}^{N}\boldsymbol e_{y_k}, & i>N.
\end{cases}
\qquad
H^{(0)}_{i,m}=W_y r_i+\boldsymbol b_y .
\tag{7}
\]

The resulting grid \(H^{(0)}\in\mathbb R^{n\times m\times D}\) contains the observed support labels and a common, context-derived initialization for the unknown query labels. Here \(D\) is the embedding width.

\textbf{Alternating attention and residual blocks.} Feature attention applies multi-head self-attention to the \(m\) cells of each record. Row attention then operates independently in each column. For the representation \(Z\) entering row attention, its operation in column \(j\) is

\[
\operatorname{RowAttn}(Z)_{:,j,:}
=
\operatorname{MHA}_{\mathrm{row}}
\!\left(Z_{:,j,:},Z_{1:N,j,:},Z_{1:N,j,:}\right).
\tag{8}
\]

The three arguments supply the query, key, and value projections, respectively \citep{ref16}. All rows supply queries, and the labeled support rows supply keys and values. Consequently, adding another query to the same batch does not change the information available to an existing query. A cell-wise feed-forward network with two linear layers and a GELU activation follows attention.

The v2 checkpoints apply layer normalization before each residual sublayer and apply a final non-affine normalization to the query target embedding before decoding. For a sublayer \(F\), the residual updates are

\[
\begin{aligned}
\operatorname{PostLN}_{F}(Z)&=\operatorname{LN}\!\left(Z+F(Z)\right),\\
\operatorname{PreLN}_{F}(Z)&=Z+F\!\left(\operatorname{LN}(Z)\right).
\end{aligned}
\tag{9}
\]

These placements follow the distinction described by \citet{ref19}. The v1 checkpoints used post-normalization; v2 moved to pre-normalization and added class-index and feature-sign augmentation during pretraining. We report only v2 checkpoints.

\textbf{Readout and model capacity.} The decoder maps \(D\) to an intermediate GELU layer of width \(2D\), then to three logits. At inference, the wrapper remaps observed support labels to contiguous indices and retains the first \(C_{\mathrm{obs}}\) logits before softmax. Evaluation then aligns the observed probability columns to the task classes and inserts zero columns for absent classes. The counts below use the three-class head. The v2 final LayerNorm is non-affine, so moving the normalization does not change the parameter count. Generic and Mix70 denote different synthetic pretraining recipes and can use the same model configuration.

\begin{table*}[t]
\centering\small
\caption{nanoMaternalPFN configurations (three-class readouts) and their role in this paper.}
\label{tab:family}
\begin{tabular}{lrrrrl}
\toprule
Size & Layers & Width & Heads & Parameters & Role \\
\midrule
Tiny & 3 & 96 & 4 & 356,547 & Main evaluation \\
Small & 4 & 128 & 4 & 829,827 & Separate pilot \\
Base & 6 & 192 & 6 & 2,750,403 & Development runs \\
\bottomrule
\end{tabular}
\end{table*}

\section{Experiments}\label{sec:4}

\subsection{Benchmark and evaluation protocol}\label{sec:4.1}

\textbf{Tasks.} The benchmark has eight public retrospective classification tasks
from seven source cohorts (Appendix~\ref{app:B.1}). Six are maternal or perinatal
endpoints: fetal state from cardiotocography, gestational diabetes and delivery
type from one PhysioNet visceral adipose tissue (VAT) cohort, low birth weight,
preterm delivery, and low umbilical arterial pH (cord acidemia). The UCI Maternal
Health Risk task predicts a recorded risk category and serves as a proxy. Pima
diabetes is a non-maternal control. The two VAT endpoints share one source cohort.

\textbf{Splits and context draws.} We group records with identical predictor
profiles before splitting and assign about 30\% of the groups to a fixed held-out
partition. Each context draw samples labeled records from the remaining partition,
with at most one record per predictor profile. The main comparison uses budgets of
16, 32 and 64 labeled records, where all eight tasks are available. This gives 471
matched draws. Every method receives the same labeled context and the same held-out
records in each draw.

\textbf{Comparator.} We compare against the official TabPFN v2 classifier
(\texttt{tabpfn} 9.2.0) with one estimator. The default configuration fits eight
estimators, so the single-estimator setting compares one model with one model.
Results for the default configuration appear in Appendix~\ref{app:D-default}.

\textbf{Metrics and uncertainty.} AUROC is binary, or macro one-vs-rest for the two
three-class tasks. Accuracy uses the top predicted class. The Brier score sums
squared probability errors over classes \citep{ref35}. ECE15 measures top-label
confidence calibration with 15 equal-width bins \citep{ref36}. We average each
metric over draws within a task, average the two VAT endpoints within their
cohort, and give the seven source cohorts equal weight. Paired differences use a
Student \(t\) interval over the seven cohort-level differences. We also report an
exact sign test over cohorts. As a reference for probability quality, we fit a
constant class-frequency predictor on each draw's labeled context.

\textbf{Exploratory status.} We inspected the benchmark during model development,
and we chose Tiny Generic for the runtime analysis after reviewing development
results. We therefore treat every interval and test in this paper as exploratory.

\subsection{Training and checkpoints}\label{sec:4.2}

Each checkpoint is pretrained on synthetic classification tasks
(Appendix~\ref{app:F}). The generic generator samples correlated features from
nonlinear transforms of latent variables and assigns labels from a noisy score.
The maternal-informed generator specifies dependencies among variables such as
age, parity, blood pressure and glucose, varies the score across hypertension,
metabolic and obstetric-history task families, and simulates rounding and
missingness. For each synthetic table, a Bernoulli draw with probability \(\rho\)
selects the maternal-informed generator. Tiny Generic uses \(\rho=0\) and Tiny Mix70
uses \(\rho=0.70\), following prior work on synthetic-prior mixtures \citep{ref07}.

Both checkpoints use the v2 replay recipe: 200,000 synthetic tables per prior,
a configured budget of 5,000 AdamW updates with an effective batch of 32 tasks, a constant learning rate
of \(5\times10^{-4}\), and checkpoint selection by query cross-entropy on separately
seeded synthetic validation tasks. The selected checkpoints are
\texttt{nanoMaternalPFN-Tiny-Generic-v2} (update 3,750; SHA-256 prefix
\texttt{439b4cbd}) and \texttt{nanoMaternalPFN-Tiny-Mix70-v2} (update 3,500; prefix
\texttt{9925caf0}). Both have 356,547 parameters.

\subsection{Discrimination and probability quality}\label{sec:4.3}

\begin{table*}[t]
\centering
\caption{Predictive metrics on 471 matched x86-64 draws with 16--64 labeled
records. Each metric gives equal weight to seven source cohorts. AUROC differences
are in percentage points relative to single-estimator TabPFN v2, with paired
seven-cohort 95\% intervals.}
\label{tab:predictive}
\small
\setlength{\tabcolsep}{4pt}
\begin{tabular}{@{}lrrrrl@{}}
\toprule
Model & AUROC & Accuracy & Brier\,\(\downarrow\) & ECE15\,\(\downarrow\) & AUROC difference [95\% CI] \\
\midrule
TabPFN v2, one estimator & 0.6873 & 0.7663 & 0.3433 & 0.0983 & Reference \\
Tiny Generic v2 & 0.6914 & 0.7452 & 0.3594 & 0.1162 & \(+0.41\) [\(-3.42\), \(+4.23\)] \\
Tiny Mix70 v2 & 0.6867 & 0.7509 & 0.3614 & 0.1157 & \(-0.05\) [\(-2.54\), \(+2.43\)] \\
\bottomrule
\end{tabular}
\end{table*}

Neither Tiny checkpoint showed a detectable AUROC difference from TabPFN v2
(Table~\ref{tab:predictive}). Both intervals span zero and allow differences of
several points in either direction. For Tiny Generic, two cohort-level effects
were positive and five negative (exact sign test \(p=0.453\)). TabPFN v2 had higher
observed accuracy and lower Brier score and ECE15 than both Tiny checkpoints. The
cohort intervals for these differences also include zero
(Appendix~\ref{app:D-paired}).

\textbf{Task-level results.} Tiny Generic had higher observed AUROC than TabPFN v2
on low birth weight, delivery type and gestational diabetes. It had lower observed
AUROC on fetal state, cord acidemia, preterm delivery, the UCI risk proxy and the
Pima control.

\textbf{Probability quality against a constant.} Figure~\ref{fig:prevalence} in Appendix~\ref{app:D-prevalence}
compares each model's Brier score with the constant fitted on the labeled context.
Both Tiny checkpoints improved on it for four of eight tasks, and TabPFN v2 for five.
All three models had worse Brier scores than the constant on cord acidemia, preterm
delivery and delivery type. Delivery type shows that ranking and probability
quality can diverge: Tiny Generic had higher observed AUROC than TabPFN v2 on this
task, while its probabilities scored worse than the constant.

\textbf{Classical comparators.} In our earlier development run, which used the
same frozen splits and TabPFN v2 Default as its PFN comparator, Tiny Generic had
higher observed AUROC than a random forest tuned within each context on the 440
common draws at 16--64 labels (0.6944 versus 0.6812). The random forest had
better observed accuracy, Brier score and ECE15. Appendix~\ref{app:D-classical}
reports all tuned classical comparators from that run.

\subsection{CPU cost and export parity}\label{sec:4.4}

We profiled one representative context for each of the 24 task and budget
settings on one AMD EPYC 9V74 x86-64 host. Each method ran in a fresh process
with one CPU thread and one query per call. First-prediction time runs from
process launch to the first returned probability, under normal operating-system
caching. Warmed latency is the median of 30 single-query calls after five warm-up
calls. Peak memory is the process resident set size. Table~\ref{tab:cpu} reports
medians across the 24 settings.

\begin{table*}[t]
\centering\small
\caption{Matched x86-64 inference cost, medians across 24 task and budget settings
(16--64 labeled records, one thread). Model file is the on-disk checkpoint or
graph.}
\label{tab:cpu}
\begin{tabular}{@{}lrrrr@{}}
\toprule
Model and runtime & First (s) & Warmed (ms) & Peak RSS (MiB) & File (MB) \\
\midrule
TabPFN v2, one estimator, PyTorch & 3.22 & 66.38 & 527 & 29.01 \\
Tiny Generic v2, PyTorch & 1.20 & 6.01 & 283 & 1.45 \\
Tiny Generic v2, ONNX Runtime & 0.34 & 4.39 & 121 & 1.52 \\
\bottomrule
\end{tabular}
\end{table*}

Under the same PyTorch runtime, Tiny Generic reached its first prediction in
1.20\,s versus 3.22\,s, ran warmed queries in 6.01\,ms versus 66.38\,ms, and used
283\,MiB versus 527\,MiB of peak memory. The ONNX Runtime row uses the same weights
exported to a 1.52\,MB graph. Part of its further reduction comes from the runtime
itself, so we compare it with TabPFN v2 only through the PyTorch rows. We did not
export TabPFN v2 to ONNX.

On all 471 draws (92,332 query presentations), all predicted labels from the ONNX
export matched the PyTorch checkpoint. Predicted probabilities differed by at most
\(8.36\times10^{-7}\), and the four reported metrics by at most
\(1.65\times10^{-8}\). The 1.45\,MB file is the PyTorch checkpoint and the
1.52\,MB file is the ONNX graph.

\subsection{Maternal-prior sweep}\label{sec:4.5}

In a separate controlled study, we trained Tiny models with maternal-informed
fractions of 0\%, 25\%, 50\%, 70\% and 100\% under a common online-training
recipe. On the 471 draws, the 70\% arm had a lower Brier score than the 0\% arm
(0.3767 versus 0.4072; difference \(-0.0306\), unadjusted 95\% source-bootstrap
interval \(-0.0509\) to \(-0.0085\); exact sign-flip \(p=0.0625\)). After Holm
adjustment across the four Brier comparisons against the 70\% arm, \(p=0.25\). We
chose the 70\% arm as the reference after the sweep, so this result is
exploratory. Both sweep arms used a different recipe from the released
checkpoints: Tiny Generic v2 scored 0.3594 on the same draws, and the released
Tiny Mix70 v2 scored 0.3614. These cross-recipe scores do not isolate the effect
of the prior. Between the two released checkpoints, the Brier difference (Mix70
minus Generic) was \(+0.0021\), with a seven-cohort 95\% \(t\) interval of
\(-0.0086\) to \(+0.0127\). Appendix~\ref{app:D-sweep} reports AUROC, accuracy and ECE15 for all
five arms.

\FloatBarrier
\section{Conclusion}\label{sec:5}

nanoMaternalPFN is a family of compact PFNs for few-label maternal and perinatal
prediction. On eight retrospective tasks with 16--64 labeled records, both Tiny
checkpoints showed no detectable AUROC difference from single-estimator TabPFN v2,
and TabPFN v2 had better observed accuracy and probability scores. Under the same
PyTorch setup on one x86-64 host, Tiny Generic needed less time to its first
prediction, less time per warmed query and less peak memory. Its ONNX export left
all predicted labels unchanged. The maternal-prior sweep did not show an improvement that
survived multiplicity adjustment. On three endpoints, no model tested gave better
probabilities than a constant fitted on the labeled context.

\ifanon\else
\section*{Acknowledgments}
This work was supported by HelpMum Africa.
\fi

\section*{Impact Statement}
Compact predictors can make retrospective experiments and CPU inference easier to
run with limited computing resources. The probabilities from every model we tested
were worse than a constant on several endpoints. Any clinical use would require a
separate assessment of reliability, cohort representativeness and the consequences
of errors.

\clearpage
\appendix
\section{Implementation Details}\label{app:B}

\subsection{Dataset preprocessing and frozen splits}\label{app:B.1}

\textbf{Datasets and endpoints.} We evaluated eight retrospective classification tasks from seven source cohorts. The two PhysioNet visceral adipose tissue (VAT) tasks use the same Brazilian pregnancy cohort of 133 participants. We treat them as two endpoints from one source cohort when estimating across-cohort uncertainty. The UCI Maternal Health Risk task predicts the source's recorded RiskLevel category, a risk proxy derived from the recorded attributes. The Pima diabetes task serves as a nonmaternal transfer control \citep{ref59,ref61}. PhysioNet provides the clinical signal and maternal measurement releases used here \citep{ref57}.

\Needspace{5\baselineskip}
\begingroup
\scriptsize
\setlength{\tabcolsep}{3pt}
\renewcommand{\arraystretch}{1.15}
\setlength{\PaperTableWidth}{\dimexpr\linewidth-36pt\relax}
\begin{longtable}{@{}>{\raggedright\arraybackslash\hspace{0pt}}p{0.23711\PaperTableWidth}>{\raggedright\arraybackslash\hspace{0pt}}p{0.23711\PaperTableWidth}>{\raggedright\arraybackslash\hspace{0pt}}p{0.18557\PaperTableWidth}>{\raggedright\arraybackslash\hspace{0pt}}p{0.07216\PaperTableWidth}>{\raggedright\arraybackslash\hspace{0pt}}p{0.08247\PaperTableWidth}>{\raggedright\arraybackslash\hspace{0pt}}p{0.08247\PaperTableWidth}>{\raggedright\arraybackslash\hspace{0pt}}p{0.10309\PaperTableWidth}@{}}
\caption{\textbf{Dataset sources, endpoints, and frozen evaluation sizes.} Predictor counts refer to the encoded feature matrix. Held-out sizes count rows. Context budgets count distinct predictor profiles per draw.}\label{tab:B.1}\\
\toprule
Task & Source and version & Endpoint & Classes & Predictors & Held-out rows & Context budgets \\
\midrule
\endfirsthead
\multicolumn{7}{@{}l@{}}{\footnotesize Table B.1 (continued)}\\
\toprule
Task & Source and version & Endpoint & Classes & Predictors & Held-out rows & Context budgets \\
\midrule
\endhead
\midrule
\endfoot
\bottomrule
\endlastfoot
Maternal health risk & UCI Maternal Health Risk, ID 863 \citep{ref51} & Recorded low, medium, or high risk category & 3 & 6 & 285 & 16, 32, 64, 128, 256 \\
Fetal state & UCI Cardiotocography, ID 193 \citep{ref52} & Expert-assigned fetal state (NSP), normal, suspect, or pathological & 3 & 21 & 639 & 16, 32, 64, 128, 256, 512 \\
Gestational diabetes & PhysioNet Maternal VAT, v1.0.0 \citep{ref53} & Recorded gestational diabetes, yes or no & 2 & 10 & 40 & 16, 32, 64 \\
Mode of delivery & PhysioNet Maternal VAT, v1.0.0 \citep{ref53} & Caesarean or vaginal delivery & 2 & 10 & 40 & 16, 32, 64 \\
Low birth weight & MASS birthwt, Rdatasets CSV snapshot \citep{ref58} & Birth weight below 2,500 g & 2 & 8 & 59 & 16, 32, 64, 128 \\
Preterm delivery & PhysioNet Term--Preterm EHG Database, v1.0.1 \citep{ref54} & Delivery at or before 37 weeks under the benchmark definition & 2 & 14 & 90 & 16, 32, 64, 128 \\
Low umbilical arterial pH & PhysioNet CTU--UHB Intrapartum Cardiotocography Database, v1.0.0 \citep{ref55} & Umbilical arterial pH below 7.15 under the benchmark definition & 2 & 6 & 190 & 16, 32, 64 \\
Pima diabetes & OpenML diabetes, ID 37, v1 \citep{ref60} & Recorded diabetes status & 2 & 8 & 231 & 16, 32, 64, 128, 256, 512 \\
\end{longtable}
\endgroup

\textbf{Feature preparation and outcome leakage.} The adapters encoded categorical predictors as numeric indicators where applicable, cast the predictor matrices to float32, and encoded class labels as integers. For Pima, zeros in plasma glucose, diastolic blood pressure, skinfold thickness, insulin, and BMI were treated as missing values. We excluded the fetal-state target NSP and the secondary morphology label CLASS from UCI Cardiotocography predictors. For low birth weight, we removed the raw birth weight, the \texttt{low} target, and the row index. For both VAT tasks, we excluded the participant identifier, both endpoint columns, gestational age at delivery, and infant birth weight. Gestational age at the VAT measurement visit was retained and converted to fractional weeks.

The Term--Preterm EHG task used recording-time header metadata, including gestational age at recording and one-hot encoded placental position. Delivery gestation and the outcome-derived Group and Premature fields were excluded from the predictors. The CTU--UHB task used six maternal variables available at entry into monitoring: age, gravidity, parity, diabetes, hypertension, and preeclampsia. Cord pH was used to construct the endpoint. Delivery mode, labor durations, fetal weight, Apgar scores, neonatal outcomes, and cardiotocography signal features were excluded. Records with missing pH or pH outside 6.5--8.0 were removed. Both PhysioNet tasks used tabular header data.

\textbf{Frozen splits and context draws.} We rounded the encoded predictors to six decimal places and hashed each row using only its predictor values. Rows with identical hashes were assigned to the same profile group, including profiles with discordant labels. A single group-wise split with seed 20261107 assigned 30\% of profile groups to the held-out partition. As a result, the held-out proportion is defined over groups and can differ from 30\% of the rows. Profile grouping used feature equality and did not establish patient identity.

The held-out partition retains every row of its assigned profiles, while support draws give each selected profile one representative. These choices weight rows and profiles differently when profiles repeat. Grouping by predictor values does not guarantee participant-level separation when participant identifiers are unavailable. The follow-up audit reports per-task discordant-profile counts and compares the two weighting policies on identical predictions (Appendix~\ref{app:D}).

At each feasible context budget \(b\), the split generator created 20 candidate draws using seeds \(20261107 + 1009b + i\), for \(i=0,\ldots,19\). Within each draw, it sampled \(b\) context groups without replacement and sampled one member row uniformly within each group, without conditioning on its label. The manifest stored the context indices, held-out indices, and SHA-256 digest of the prepared arrays. Methods evaluated on the same draw received the same rows. The development benchmark retained 671 eligible draws per standalone method across 34 task-by-budget cells, each reusing the fixed held-out partition for its task. The tuned classical comparison had 640 eligible draws per method because its cross-validation required at least two examples in every class represented in the context.

\subsection{Training and model selection}
The replay trainers used AdamW with \(\beta_1=0.9\), \(\beta_2=0.999\),
\(\epsilon=10^{-8}\) and weight decay \(0.01\), with global gradient norm
clipped at 1.0. The effective batch was 32 tasks over four microbatches
of eight. Query cross-entropy was the training objective. The original
v2 Tiny replay recipe used a constant learning rate of \(5\times10^{-4}\).
The v2 Base schedule included a 250-update warmup to \(2\times10^{-4}\)
and cosine decay. The replay and controlled runs used training seed
20261107 and validation seed 20271008. Controlled runs evaluated 16
synthetic tables at each of six context sizes every 250 steps, giving
the six mean losses equal weight. The best synthetic losses selected
the checkpoints in the controlled prior sweep. The separate 70\%
controlled arm completed 5,000 updates and used weights at step 3,750.
Appendix~\ref{app:F} documents synthetic task generation.

\subsection{Block information flow}\label{app:B-block}
\begin{figure*}[htbp]
\centering
\includegraphics[width=0.96\textwidth]{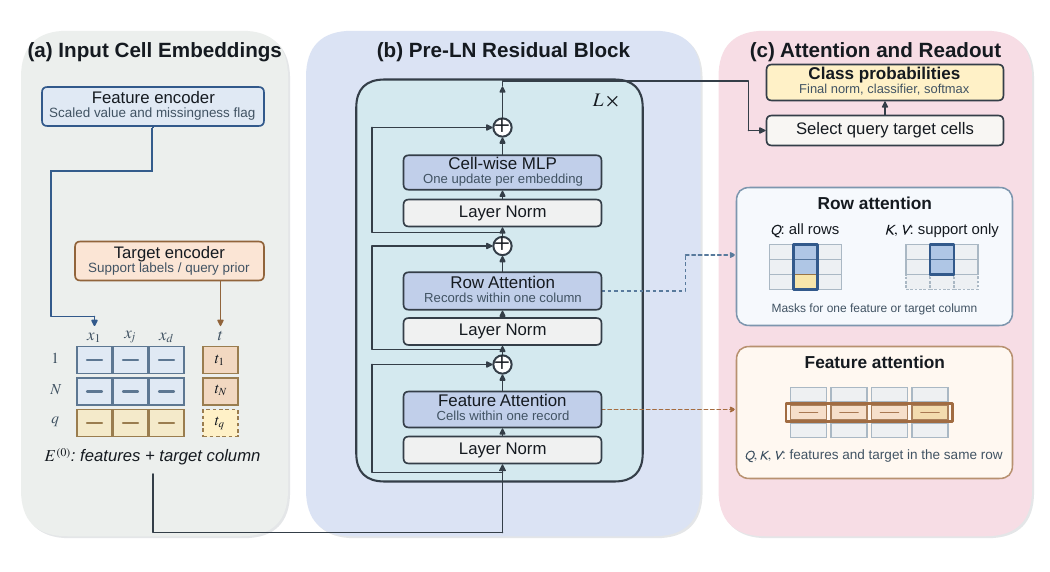}
\caption{Information flow through one nanoMaternalPFN block. (a) Input cell
embeddings for features and the target column. (b) The pre-normalization residual
block: feature attention within each record, row attention within each column, and a
cell-wise MLP. (c) Attention masks and readout: in row attention every row queries,
while only support rows provide keys and values.}
\label{fig:block}
\end{figure*}

Figure~\ref{fig:block} expands one block of the backbone in Figure~\ref{fig:overview}.

\subsection{Comparator and checkpoints}
The headline comparator is the official TabPFN v2 classifier from \texttt{tabpfn}
9.2.0 with \texttt{n\_estimators=1} (checkpoint SHA-256 prefix \texttt{cf8c519c},
29,009,539 bytes). The released Tiny checkpoints are
\texttt{nanoMaternalPFN-Tiny-Generic-v2} (SHA-256 prefix \texttt{439b4cbd},
1,449,354 bytes, selected at update 3,750) and \texttt{nanoMaternalPFN-Tiny-Mix70-v2}
(prefix \texttt{9925caf0}, selected at update 3,500). The ONNX export of Tiny Generic
v2 has 1,523,543 bytes (prefix \texttt{68aca543}) and was produced with PyTorch 2.5.1
\citep{ref64} and ONNX Runtime 1.20.1 \citep{ref65}.

\subsection{Statistical analysis}
For each metric we average matched draws within a task, average the two VAT
endpoints within their cohort, and weight the seven source cohorts equally. Paired
intervals in the headline run are Student \(t\) intervals over the seven
cohort-level differences, and we report an exact two-sided sign test over cohorts.
The development run used 20,000 source-level bootstrap resamples \citep{ref40} and exact
sign-flip tests over the \(2^7=128\) sign assignments, with Holm adjustment \citep{ref39} across
16 prespecified AUROC contrasts. With seven cohorts, the smallest attainable
two-sided sign-flip \(p\) is \(2/128\), and the smallest Holm-adjusted value across
16 contrasts is 0.25. We treat all intervals and tests as exploratory.

\subsection{Reproduction}
The repository contains the task-by-context metrics, architecture
source revision, configuration receipts, checkpoint and input hashes,
and a script that verifies the common task and budget keys and rebuilds the main
comparison figures. Rerunning predictions requires the original weights
and matching frozen task arrays in addition to the published aggregate
metrics. The frozen-input hash file and the archive inventory identify the inputs for
each historical experiment.

\FloatBarrier
\section{Limitations}\label{app:C}

\textbf{Small retrospective benchmark.} Seven source cohorts limit precision even
with hundreds of context draws, and draws reuse the held-out records within each
task. Some datasets are small or historical. We treat all intervals and tests as
exploratory.

\textbf{Probability quality.} TabPFN v2 had lower Brier score and calibration
error, and a constant class-frequency predictor beat all three models on three
endpoints. The results support ranking, not risk estimates.

\textbf{Synthetic priors.} The maternal-informed generator uses hand-specified
relationships, label thresholds and missingness rules, which can differ from the
data at a given site.

\FloatBarrier
\section{Additional Results}\label{app:D}

Each subsection names the run it comes from. The headline run is the 471-draw
x86-64 comparison with single-estimator TabPFN v2 (Section~\ref{sec:4}). The
development run used the same frozen splits and the same Tiny v2 checkpoints, with
TabPFN v2 Default (eight estimators) as its PFN comparator and 671 eligible draws
across budgets of 16--512 labeled records.

\subsection{Paired accuracy and probability contrasts (headline run)}\label{app:D-paired}
The differences in Table~\ref{tab:paired} use the 471 draws of
Table~\ref{tab:predictive}. Intervals are Student \(t\) intervals over the seven
cohort-level paired differences. For Tiny Generic AUROC, the exact sign-flip test
of the mean gives \(p=0.859\).

\begin{table}[htbp]
\centering
\caption{Differences from single-estimator TabPFN v2 in original metric units
(471 x86-64 draws, 16--64 labeled records). Positive Brier and ECE15 differences
favor TabPFN v2.}
\label{tab:paired}
\begin{tabular}{lrrl}
\toprule
Checkpoint & Metric & Difference & 95\% CI \\
\midrule
Tiny Generic v2 & Accuracy & \(-0.0210\) & [\(-0.0487\), \(+0.0066\)] \\
 & Brier & \(+0.0161\) & [\(-0.0155\), \(+0.0477\)] \\
 & ECE15 & \(+0.0180\) & [\(-0.0046\), \(+0.0406\)] \\
Tiny Mix70 v2 & Accuracy & \(-0.0154\) & [\(-0.0389\), \(+0.0082\)] \\
 & Brier & \(+0.0182\) & [\(-0.0083\), \(+0.0446\)] \\
 & ECE15 & \(+0.0174\) & [\(-0.0210\), \(+0.0558\)] \\
\bottomrule
\end{tabular}
\end{table}

\IfFileExists{figures/task-auroc-forest.pdf}{\subsection{Task-level discrimination and reliability (headline run)}\label{app:D-tasklevel}}{}
\IfFileExists{figures/task-auroc-forest.pdf}{%
\begin{figure}[htbp]
\centering
\includegraphics[width=\linewidth]{figures/task-auroc-forest.pdf}
\caption{Task-level AUROC differences from single-estimator TabPFN v2 at 16--64
labeled records. Intervals are percentile bootstraps over draws within a task. Draws
reuse held-out records, so these intervals understate uncertainty.}
\label{fig:taskforest}
\end{figure}}{}
\IfFileExists{figures/reliability.pdf}{%
\begin{figure*}[htbp]
\centering
\includegraphics[width=\textwidth]{figures/reliability.pdf}
\caption{Top-label reliability diagrams on the 471 headline draws, with 15
equal-width confidence bins. Each source cohort receives equal weight. Grey bars show
the share of predictions in each bin. The dashed line marks perfect calibration.}
\label{fig:reliability}
\end{figure*}}{}

\subsection{Brier skill against the context prevalence (headline run)}\label{app:D-prevalence}
\begin{figure}[htbp]
\centering
\includegraphics[width=\linewidth]{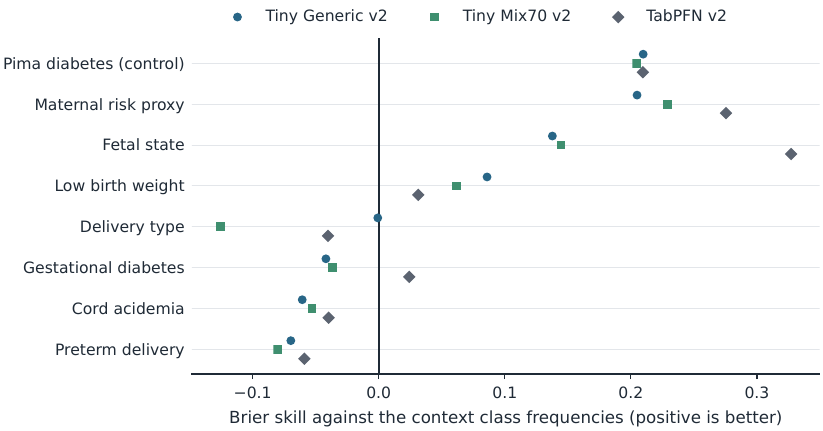}
\caption{Task-level Brier skill against a constant class-frequency predictor fitted
on each draw's labeled context (471 draws, 16--64 labeled records). Positive skill
means a lower Brier score than the constant.}
\label{fig:prevalence}
\end{figure}

\subsection{arm64 replay (sensitivity check)}\label{app:D-arm64}
An earlier replay of the same 471-draw comparison ran on an arm64 machine. Tiny
Generic minus single-estimator TabPFN v2 was \(+0.39\) pp AUROC [\(-2.32\),
\(+3.20\)], \(-2.16\) pp accuracy [\(-4.39\), \(-0.42\)], \(+0.0162\) Brier
[\(-0.0043\), \(+0.0412\)] and \(+1.75\) pp ECE15 [\(+0.35\), \(+3.71\)], with
seven-source 95\% intervals. The arm64 accuracy and ECE15 intervals exclude zero,
while the x86-64 intervals do not. The available receipts do not identify a single
cause for the difference between the two replays. We report the x86-64 run as
primary because the cost measurements use the same host.

\subsection{TabPFN v2 Default comparator (development run)}\label{app:D-default}
\label{app:D-default-budgets}
On arm64, single-estimator TabPFN v2 had 0.165 times the warmed latency of the
default eight-estimator configuration and 0.47 pp lower AUROC. In the development
run at 16--64 labels, mean AUROC was 0.6916 for TabPFN v2 Default, 0.6914 for Tiny
Generic and 0.6867 for Tiny Mix70. The paired differences from Default were
\(-0.03\) pp [\(-2.78\), \(+2.80\)] for Tiny Generic and \(-0.49\) pp [\(-2.01\),
\(+1.46\)] for Tiny Mix70, using source-bootstrap intervals.

\begin{figure*}[htbp]
\centering
\includegraphics[width=\textwidth]{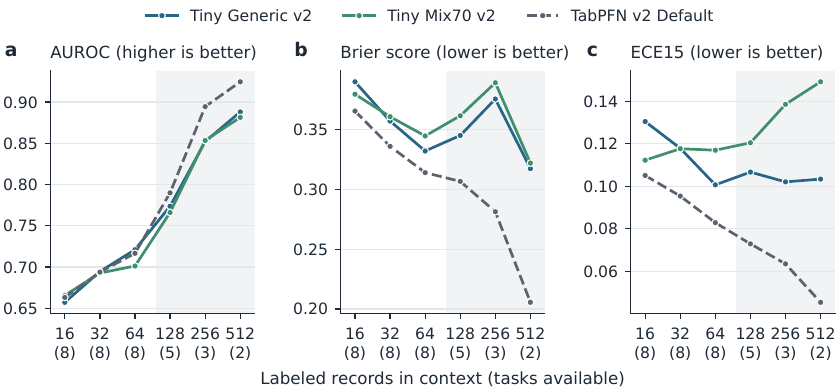}
\caption{Scores by labeled-context budget in the development run (TabPFN v2 Default,
dashed). Each point averages matched draws within task and weights source cohorts
equally. The shaded region marks budgets where fewer than eight tasks are available
(task counts in parentheses), so changes there mix context size with task
composition. Points are means without intervals.}
\label{fig:budgets}
\end{figure*}

Figure~\ref{fig:budgets} extends the comparison to larger budgets. Task coverage
falls from eight tasks at 64 labels to five, three and two tasks at 128, 256 and
512, so changes across budgets mix context size with task composition. At every
budget above 64, TabPFN v2 Default had higher observed AUROC and lower Brier score
than both Tiny checkpoints. On the fixed task set through 512 labels, Tiny Mix70
AUROC rose from 0.7726 to 0.8815 while its ECE15 rose from 0.1213 to 0.1492, and
the ECE15 of TabPFN v2 Default fell from 0.1051 to 0.0454.

\subsection{Tuned classical comparators (development run)}\label{app:D-classical}
Each classical method was tuned within the labeled context by randomized search
\citep{ref32} over up to eight configurations, using scikit-learn \citep{ref31},, ranked by mean log loss in up to three stratified
folds, and refit on the full context (Appendix~\ref{app:B}). Cross-validation
needs at least two records per observed class, so the common draw set at 16--64
labels has 440 draws. On these draws, Tiny Generic had higher observed AUROC than
the tuned random forest (0.6944 versus 0.6812), and the random forest had better
observed accuracy, Brier score and ECE15. Table~\ref{tab:classical} gives the
scores by budget. On all 640 common draws across budgets, CatBoost reached 0.6883
AUROC.

With the original grids, XGBoost and LightGBM often fitted trees with no splits at
16--64 labels (59.8\% and 24.7\% of fits). Split-permissive settings reduced these
rates to 4.6\% and 2.0\%, raised AUROC by 4.69 and 5.57 pp, and raised ECE15 by
3.09 and 11.90 pp.

\begin{table*}[htbp]
\centering\small
\caption{Development-run scores \(\times100\) on the common draws eligible for
classical tuning (127, 154 and 159 draws at 16, 32 and 64 labels). Lower Brier and
ECE15 are better.}
\label{tab:classical}
\setlength{\tabcolsep}{3.5pt}
\begin{tabular}{@{}lrrrrrrrrr@{}}
\toprule
 & \multicolumn{3}{c}{AUROC} & \multicolumn{3}{c}{Brier} & \multicolumn{3}{c}{ECE15} \\
\cmidrule(lr){2-4}\cmidrule(lr){5-7}\cmidrule(l){8-10}
Method & 16 & 32 & 64 & 16 & 32 & 64 & 16 & 32 & 64 \\
\midrule
Tiny Generic v2 & 65.7 & 69.6 & 72.1 & 39.2 & 35.7 & 33.2 & 13.1 & 11.9 & 10.1 \\
Tiny Mix70 v2 & 66.6 & 69.5 & 70.1 & 38.4 & 36.1 & 34.5 & 11.6 & 12.0 & 11.7 \\
TabPFN v2 Default & 66.7 & 69.7 & 71.7 & 36.5 & 33.3 & 31.3 & 10.5 & 9.4 & 8.2 \\
Logistic regression & 64.1 & 68.2 & 70.7 & 39.4 & 35.2 & 33.0 & 11.6 & 9.4 & 8.6 \\
Random forest & 62.9 & 68.9 & 71.5 & 37.9 & 34.1 & 32.0 & 10.4 & 9.5 & 9.2 \\
XGBoost & 56.2 & 61.2 & 66.9 & 40.1 & 37.4 & 33.9 & 10.1 & 9.6 & 9.0 \\
LightGBM & 57.9 & 53.4 & 68.3 & 43.8 & 41.2 & 35.2 & 15.0 & 9.5 & 11.3 \\
\bottomrule
\end{tabular}
\end{table*}

\subsection{TabSwift (separate arm64 run)}\label{app:D-tabswift}
We evaluated the official TabSwift checkpoint with one inference view on the 671
development draws and profiled it in 102 CPU settings on arm64. It reached 0.7037
AUROC, and its AUROC differences from both Tiny checkpoints had intervals spanning
zero. TabSwift had better observed probability metrics. At 16--64 labels, Tiny's
warmed latency was about 0.28 times TabSwift's, and TabSwift was faster in the two
512-label settings. This run did not use the matched x86-64 protocol of
Section~\ref{sec:4.4}.

\subsection{Support-only temperature scaling (development run)}\label{app:D-temp}
We fitted a single temperature on out-of-fold predictions within the labeled
context. Tiny Mix70 ECE15 fell by 1.15 pp, with an interval spanning zero, and
accuracy was unchanged. Context setup took 4.88 times (Tiny Generic) and 4.71 times
(Tiny Mix70) as long, with little change in warmed latency. This did not establish
a reliable calibration fix.

\subsection{Training ablations and the full prior sweep (development run)}\label{app:D-sweep}
\label{app:D-ablations}
The controlled Tiny runs used online synthetic generation and a 5,000-update
budget. The reference used pre-normalization, the missingness indicator, class and
sign augmentation, a constant learning rate and a 70\% maternal mixture. Each
ablation changes one choice. Table~\ref{tab:ablations} reports paired differences
on the 671 development draws across all budgets. Holm adjustment covers the 16
AUROC contrasts prespecified for that run, which also included comparisons not
reported in this paper. We keep that adjustment rather than recompute it over a
smaller set.

\begin{figure*}[htbp]
\centering
\includegraphics[width=\textwidth]{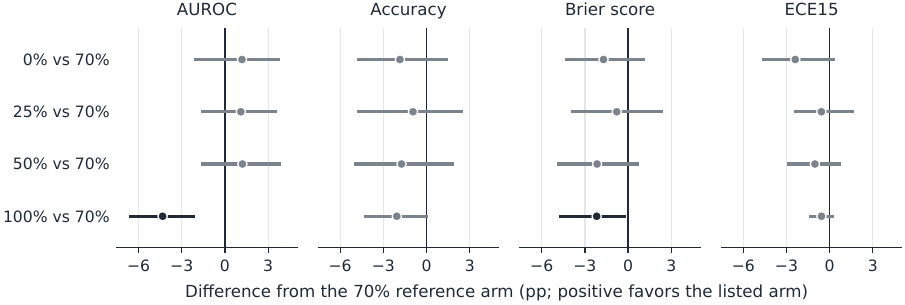}
\caption{Controlled prior sweep in the development run (671 draws). Each point is
the paired difference of one arm from the 70\% reference with a source-bootstrap
95\% interval. Positive values favor the listed arm in every panel, so for Brier
and ECE15 a positive value means a lower score. Dark intervals exclude zero before
multiplicity adjustment.}
\label{fig:sweep}
\end{figure*}

In the prior sweep (Figure~\ref{fig:sweep}), the 0\%, 25\% and 50\% arms had higher AUROC point estimates
than the 70\% reference and worse accuracy, Brier score and ECE15. The 100\% arm had
the lowest AUROC. The 70\% arm had the best observed accuracy, Brier score and
ECE15 in the sweep.

\begin{table*}[htbp]
\centering\small
\caption{Controlled ablations in the development run (671 draws, seven source
cohorts). Differences are in percentage points; positive values favor the listed
configuration, so Brier and ECE15 columns report reference minus configuration
(\(\times100\)). AUROC intervals are source-bootstrap 95\% intervals. Holm \(p\)
covers 16 prespecified AUROC contrasts.}
\label{tab:ablations}
\setlength{\tabcolsep}{3pt}
\begin{tabular}{@{}llrlrrrr@{}}
\toprule
Configuration & Reference & \(\Delta\)AUROC & [95\% CI] & Holm \(p\) & \(\Delta\)Acc. & Brier & ECE15 \\
\midrule
Post-normalization & Tiny ref. & \(-1.37\) & [\(-2.83\), \(-0.06\)] & 1.00 & \(-1.34\) & \(-1.90\) & \(-1.63\) \\
No class permutation & Tiny ref. & \(-2.41\) & [\(-4.92\), \(-0.35\)] & 1.00 & \(-9.01\) & \(-10.78\) & \(-6.49\) \\
No feature sign flips & Tiny ref. & \(-1.33\) & [\(-2.42\), \(-0.10\)] & 1.00 & \(-3.19\) & \(-2.47\) & \(-0.26\) \\
No missingness indicator & Tiny ref. & \(+0.09\) & [\(-1.69\), \(+1.82\)] & 1.00 & \(+0.15\) & \(+0.004\) & \(-0.47\) \\
Cosine schedule & Tiny ref. & \(+1.09\) & [\(-0.17\), \(+2.35\)] & 1.00 & \(-1.26\) & \(-0.91\) & \(-1.66\) \\
\midrule
0\% maternal & 70\% & \(+1.18\) & [\(-2.02\), \(+3.74\)] & 1.00 & \(-1.85\) & \(-1.71\) & \(-2.39\) \\
25\% maternal & 70\% & \(+1.11\) & [\(-1.57\), \(+3.49\)] & 1.00 & \(-0.94\) & \(-0.79\) & \(-0.57\) \\
50\% maternal & 70\% & \(+1.21\) & [\(-1.53\), \(+3.80\)] & 1.00 & \(-1.73\) & \(-2.15\) & \(-1.03\) \\
100\% maternal & 70\% & \(-4.33\) & [\(-6.54\), \(-2.17\)] & 0.50 & \(-2.06\) & \(-2.18\) & \(-0.57\) \\
\midrule
10,000 updates & 5,000 & \(+0.57\) & [\(-0.95\), \(+2.47\)] & 1.00 & \(-1.38\) & \(+2.20\) & \(+2.89\) \\
20,000 updates & 5,000 & \(+0.86\) & [\(-1.62\), \(+3.16\)] & 1.00 & \(-4.55\) & \(+0.74\) & \(+0.80\) \\
\bottomrule
\end{tabular}
\end{table*}

\subsection{Profile weighting}\label{app:D-profile}
UCI Maternal Health Risk has 1,014 rows and 416 unique predictor profiles, of which
35 have discordant labels. CTU--UHB has 552 rows and 176 unique profiles, of which
36 have discordant labels. A follow-up audit kept each row's outcome, divided its
weight by the profile multiplicity, and compared row and profile weighting on
identical predictions for all eight tasks.

\subsection{Small pilot}\label{app:small-pilot}
Small has 829,827 parameters (4 layers, width 128). We trained it separately on CPU
with a 70\% maternal mixture, online synthetic generation at budgets of 16--64,
class and sign augmentation, and AdamW at a learning rate of \(3\times10^{-4}\). The
run completed 1,500 updates, and synthetic validation cross-entropy selected the
checkpoint at update 1,250. Small used a different recipe from Tiny and Base, so the
three sizes do not form a scaling comparison, and Small is not part of the headline
evaluation.

\FloatBarrier
\section{Synthetic Priors and Task Generation}\label{app:F}

\subsection{Task-level prior mixture}\label{app:F.1}

The prior is a distribution over \textbf{whole labeled tables}. Let \(N\) be the number of rows, \(d\) the number of features, and \(K\in\{2,3\}\) the number of classes in this appendix. Conditional on these dimensions, we draw one generator indicator \(G\) for the table:

\[
G\sim\operatorname{Bernoulli}(\rho),\qquad
(X,y)\mid G,N,d,K\sim
\begin{cases}
\mathcal P_{\mathrm{maternal}}(\cdot\mid N,d,K), & G=1,\\
\mathcal P_{\mathrm{generic}}(\cdot\mid N,d,K), & G=0.
\end{cases}
\]

The same generator produces the rows later assigned to the labeled context and the query set. The default is \(\rho=0.70\), so each table has a 70\% probability of being drawn from the maternal-informed generator. The realized fraction in a finite replay archive can vary around 70\%. The generic component uses a nonlinear projection of Gaussian latent variables, a noisy score, and a table-specific random masking rate, as defined in Appendix\nobreakspace{}\ref{app:F.2}.

\begingroup
\footnotesize
\setlength{\tabcolsep}{3pt}
\renewcommand{\arraystretch}{1.08}
\setlength{\PaperTableWidth}{\dimexpr\linewidth-12pt\relax}
\PaperNumberTable{F.1}
\begin{longtable}{@{}>{\raggedright\arraybackslash\hspace{0pt}}p{0.34352\PaperTableWidth}>{\raggedright\arraybackslash\hspace{0pt}}p{0.27184\PaperTableWidth}>{\raggedright\arraybackslash\hspace{0pt}}p{0.38464\PaperTableWidth}@{}}
\caption{\textbf{Maternal task probabilities used in the reported training runs.}}\label{tab:F.1}\\
\toprule
Study & Maternal task probability \(\rho\) & Sampling and evaluation details \\
\midrule
\endfirsthead
\multicolumn{3}{@{}l@{}}{\footnotesize Table F.1 (continued)}\\
\toprule
Study & Maternal task probability \(\rho\) & Sampling and evaluation details \\
\midrule
\endhead
\midrule
\endfoot
\bottomrule
\endlastfoot
Released Tiny Generic v2 and Tiny Mix70 v2 & \(0\) and \(0.70\) & Tiny Generic uses only the generic generator. Tiny Mix70 draws a generator for each table. \\
Controlled prior sweep & \(0,\ 0.25,\ 0.50,\ 0.70,\ 1.00\) & The 70\% arm also served as the controlled training reference. \\
\end{longtable}
\endgroup

\textbf{Table shape and context sampling.} The full replay recipe draws \(N\) uniformly from the integers 32 through 576, \(d\) uniformly from 5 through 16, and \(K\) uniformly from \(\{2,3\}\). It initializes a separate random stream for each archive index using SeedSequence({[}seed, index{]}). At training time, the replay sampler selects an eligible class-count and context-budget pair, samples tables with replacement from the matching class count and sufficient row count, and selects rows and feature columns without replacement within each table. The first \(b\) selected rows form the context and the next eight form the query set. The controlled online trainer instead chooses \(b\), \(d\), and \(K\) once per microbatch and generates each table directly with \(N=b+8\). Both recipes use the context budgets \(\{16,32,64,128,256,512\}\).

\subsection{Generic task generator}\label{app:F.2}

\textbf{Latent variables and features.} Each generic table draws a new projection matrix \(W\in\mathbb R^{6\times d}\) with independent standard normal entries. Each row \(i\) draws its own six-dimensional latent vector \(z_i\). The complete feature vector \(x_i^\ast\) is

\[
z_i\overset{\mathrm{iid}}{\sim}\mathcal N(0,I_6),
\qquad
x_i^\ast=\tanh(W^\top z_i)+\epsilon_i,
\qquad
\epsilon_i\overset{\mathrm{iid}}{\sim}\mathcal N(0,0.25^2I_d),
\]

where \(\tanh\) acts elementwise. Rows share \(W\) and have independent latent vectors and feature noise.

\textbf{Score and labels.} The table also draws a new score coefficient vector \(\beta\sim\mathcal N(0,I_d)\). It computes each score from the complete feature vector before masking:

\[
s_i=\beta^\top x_i^\ast+\eta_i,
\qquad
\eta_i\overset{\mathrm{iid}}{\sim}\mathcal N(0,0.50^2).
\]

Let \(Q_q(s)\) be the empirical \(q\)-quantile of the scores in the full generated table. For binary tasks, the standard recipe draws an upper-tail fraction \(\pi\sim\operatorname{Uniform}(0.10,0.48)\) and sets \(y_i=\mathbf 1\{s_i\ge Q_{1-\pi}(s)\}\). For three-class tasks, it sets

\[
y_i=
\mathbf 1\{s_i\ge Q_{0.48}(s)\}
+
\mathbf 1\{s_i\ge Q_{0.82}(s)\}.
\]

Both rules use table-relative thresholds.

\textbf{Feature masking and augmentation.} Each generic table draws one masking probability \(q\sim\operatorname{Uniform}(0.01,0.10)\). Conditional on \(q\), the generator masks entries independently:

\[
M_{ij}\mid q\overset{\mathrm{iid}}{\sim}\operatorname{Bernoulli}(q),
\qquad
X_{ij}=
\begin{cases}
\mathrm{NaN}, & M_{ij}=1,\\
X^\ast_{ij}, & M_{ij}=0.
\end{cases}
\]

The v2 replay recipe then draws a uniform permutation of the \(K\) class identities for each table. With probability \(0.5\), it also draws an independent sign for each feature column and apply that sign to the entire column. The v1 recipe left both augmentations disabled. The controlled ablations toggle them separately.

\subsection{Maternal-informed generator}\label{app:F.3}

For each table assigned to the maternal-informed component, we draw one of four families uniformly. The families share the same feature-sampling equations and differ in how they weight the components of the latent score. \textbf{All distributions, dependencies, coefficients, and thresholds in this section are hand-specified simulator settings.}

\Needspace{5\baselineskip}
\begingroup
\footnotesize
\setlength{\tabcolsep}{3pt}
\renewcommand{\arraystretch}{1.08}
\setlength{\PaperTableWidth}{\dimexpr\linewidth-18pt\relax}
\PaperNumberTable{F.2}
\begin{longtable}{@{}>{\raggedright\arraybackslash\hspace{0pt}}p{0.20537\PaperTableWidth}>{\raggedright\arraybackslash\hspace{0pt}}p{0.44312\PaperTableWidth}>{\raggedright\arraybackslash\hspace{0pt}}p{0.20537\PaperTableWidth}>{\raggedright\arraybackslash\hspace{0pt}}p{0.14613\PaperTableWidth}@{}}
\caption{\textbf{Base variables, sampling distributions, and dependencies.} The table gives the variables in their initial column order. Write \(C_{[a,b]}(x)\) for clipping to \([a,b]\), \(Z_\sigma\) for a draw from \(\mathcal N(0,\sigma^2)\), \(J_p\) for a Bernoulli draw with probability \(p\), and \(E_\theta\) for an exponential draw with scale \(\theta\). The factors in \(J_pE_\theta\) are independent. Each occurrence of \(Z\), \(J\), or \(E\) denotes a fresh row-level draw. The parity switch is shared by the table.}\label{tab:F.2}\\
\toprule
Variable & Hand-specified sampling rule & Dependencies & Direct score term \\
\midrule
\endfirsthead
\multicolumn{4}{@{}l@{}}{\footnotesize Table F.2 (continued)}\\
\toprule
Variable & Hand-specified sampling rule & Dependencies & Direct score term \\
\midrule
\endhead
\midrule
\endfoot
\bottomrule
\endlastfoot
Age \(A\) & \(C_{[14,49]}(14+\operatorname{Gamma}(3.8,3.5))\), with shape 3.8 and scale 3.5 & None & Age \\
Parity \(P\) & With probability \(0.20\), set parity to zero for every row in the table. Otherwise draw \(\operatorname{Poisson}(\max\{0.1,0.22(A-16)\})\) independently per row. & Age and the table-level parity switch & History \\
Systolic pressure \(U\) & \(C_{[80,210]}(110+0.35(A-25)+0.35(B-23)+Z_{10}+J_{0.20}E_{22})\) & Age and BMI & Pressure \\
Diastolic pressure \(V\) & \(C_{[48,130]}(0.62U+3+Z_6)\) & Systolic pressure & Pressure \\
Glucose \(L\) & \(C_{[3,22]}(3.9+\exp(0.035(B-22)+Z_{0.25})+J_{0.15}E_3)\) & BMI & Metabolic \\
BMI \(B\) & \(C_{[15,52]}(15+\exp(2.2+Z_{0.4}))\) & None & Metabolic \\
Hemoglobin \(H\) & \(C_{[4.5,16.5]}(11.4-0.16P+Z_{1.4})\) & Parity & History \\
Heart rate \(R\) & \(C_{[55,145]}(78+0.12(U-115)-1.8(H-11)+Z_8)\) & Systolic pressure and hemoglobin & None \\
Temperature \(T\) & \(C_{[35.5,41]}(36.8+Z_{0.45})\) & None & None \\
Gestational age \(W\) & \(\operatorname{Uniform}(8,40)\) & None & None \\
\end{longtable}
\endgroup

\textbf{Feature construction.} With \(d\leq10\), the generator retains the first \(d\) columns in Table\nobreakspace{}\ref{tab:F.2}. With \(d>10\), it keeps all ten base columns and appends \(d-10\) nonlinear projections. For the base row \(v_i=(A_i,P_i,U_i,V_i,L_i,B_i,H_i,R_i,T_i,W_i)\), the additional features are

\[
x_{i,\mathrm{extra}}=\tanh\!\left((v_i\oslash a)M\right),
\qquad
a=(30,3,120,80,5,25,11,80,37,25),
\]

where \(\oslash\) is elementwise division and \(M\in\mathbb R^{10\times(d-10)}\) has independent, unscaled \(\mathcal N(0,1)\) entries drawn once per table. The score uses the full set of base variables, including any variables omitted from the returned features. The generator permutes the retained feature columns once per table after applying the measurement and missingness rules in Appendix\nobreakspace{}\ref{app:F.4}.

\textbf{Latent score and task families.} Let \([x]_+=\max(0,x)\). We define four score components for each generated row, suppressing the row index:

\[
\begin{aligned}
r_{\mathrm{pressure}} &=
0.07[U-135]_+^{1.35}+0.08[V-88]_+^{1.3},\\
r_{\mathrm{metabolic}} &=
0.06[L-5.5]_+[B-25]_+,\\
r_{\mathrm{history}} &=
0.50\mathbf 1\{P=0\}+0.23[P-4]_+^{1.3}+0.30[10-H]_+^{1.4},\\
r_{\mathrm{age}} &=
0.05[19-A]_+^{1.5}+0.07[A-34]_+^{1.4}.
\end{aligned}
\]

For family \(f\), the row score is \(s_i=w_f^\top r_i+\xi_i\), where \(\xi_i\sim\mathcal N(0,0.8^2)\) independently across rows and \(r_i\) follows the component order above.

\begingroup
\scriptsize
\setlength{\tabcolsep}{3pt}
\renewcommand{\arraystretch}{1.08}
\setlength{\PaperTableWidth}{\dimexpr\linewidth-30pt\relax}
\PaperNumberTable{F.3}
\begin{longtable}{@{}>{\raggedright\arraybackslash\hspace{0pt}}p{0.19194\PaperTableWidth}>{\raggedright\arraybackslash\hspace{0pt}}p{0.10582\PaperTableWidth}>{\raggedright\arraybackslash\hspace{0pt}}p{0.10582\PaperTableWidth}>{\raggedright\arraybackslash\hspace{0pt}}p{0.10582\PaperTableWidth}>{\raggedright\arraybackslash\hspace{0pt}}p{0.10582\PaperTableWidth}>{\raggedright\arraybackslash\hspace{0pt}}p{0.38478\PaperTableWidth}@{}}
\caption{\textbf{Hand-specified family weights.} Each family has probability \(1/4\) conditional on drawing a maternal-informed table.}\label{tab:F.3}\\
\toprule
Family & Pressure & Metabolic & History & Age & Score construction \\
\midrule
\endfirsthead
\multicolumn{6}{@{}l@{}}{\footnotesize Table F.3 (continued)}\\
\toprule
Family & Pressure & Metabolic & History & Age & Score construction \\
\midrule
\endhead
\midrule
\endfoot
\bottomrule
\endlastfoot
Hypertension & 1.8 & 0.8 & 0.5 & 1.0 & Emphasizes the pressure term \\
Metabolic & 0.7 & 2.0 & 0.5 & 0.7 & Emphasizes the glucose--BMI interaction \\
Obstetric history & 0.5 & 0.5 & 2.0 & 1.0 & Emphasizes the parity and hemoglobin term \\
Equal-weight composite & 1.0 & 1.0 & 1.0 & 1.0 & Weights the four components equally and uses the same score noise and corruption rules as the other families \\
\end{longtable}
\endgroup

\subsection{Label construction and corruption}\label{app:F.4}

\textbf{Score-to-label mapping.} Let \(Q_q(s)\) denote the empirical \(q\)-quantile of the scores in the full generated table. For a binary task, the standard generator draws a table-level upper-tail fraction \(\pi\sim\operatorname{Uniform}(0.10,0.48)\). For a three-class task, it uses the 48th and 82nd percentiles. The resulting labels are

\[
y_i=
\begin{cases}
\mathbf 1\{s_i\ge Q_{1-\pi}(s)\}, & K=2,\\[2pt]
\mathbf 1\{s_i\ge Q_{0.48}(s)\}+\mathbf 1\{s_i\ge Q_{0.82}(s)\}, & K=3.
\end{cases}
\]

The thresholds are calculated before context and query rows are selected. Feature rounding and masking leave the score used to assign labels unchanged.

\Needspace{5\baselineskip}
\begingroup
\footnotesize
\setlength{\tabcolsep}{3pt}
\renewcommand{\arraystretch}{1.08}
\setlength{\PaperTableWidth}{\dimexpr\linewidth-6pt\relax}
\PaperNumberTable{F.4}
\begin{longtable}{@{}>{\raggedright\arraybackslash\hspace{0pt}}p{0.42692\PaperTableWidth}>{\raggedright\arraybackslash\hspace{0pt}}p{0.57308\PaperTableWidth}@{}}
\caption{\textbf{Measurement and missingness rules in the standard maternal-informed generator.} The rules act on the retained features before column permutation.}\label{tab:F.4}\\
\toprule
Mechanism & Exact simulation rule \\
\midrule
\endfirsthead
\multicolumn{2}{@{}l@{}}{\footnotesize Table F.4 (continued)}\\
\toprule
Mechanism & Exact simulation rule \\
\midrule
\endhead
\midrule
\endfoot
\bottomrule
\endlastfoot
Blood-pressure rounding & If \(d\geq4\), enable rounding for the table with probability \(0.65\). Within an enabled table, select each row independently with probability \(0.60\). Round both pressure values in a selected row to the nearest multiple of five using the same row mask. \\
Random missingness & Draw a masking probability \(q\sim\operatorname{Uniform}(0.01,0.08)\) once per table. Given \(q\), replace each feature entry independently with NaN with probability \(q\). \\
Covariate-dependent glucose missingness & If \(d\geq6\), additionally mask glucose with probability \(0.35\) for rows with \(A<30\) and \(B<25\), using the underlying generated age and BMI. \\
Score-dependent BMI missingness & If \(d\geq6\), choose \(Q_{0.20}(s)\) or \(Q_{0.80}(s)\) with equal probability. Independently choose the side of that threshold, above or below, with equal probability. Mask BMI with probability \(0.30\) among rows strictly on the selected side. \\
\end{longtable}
\endgroup

The threshold choice and the side choice in the last rule are separate draws. The mechanism therefore includes masks over wider score ranges as well as masks concentrated in a tail.

\subsection{Augmentation and support--query sampling}\label{app:F.5}

\textbf{Table-level augmentation.} The v2 replay recipe draws a uniform permutation \(\pi\) of the \(K\) class indices and apply \(y_i\leftarrow\pi(y_i)\) to every row in the table. Support and query rows therefore share the same class mapping. Independently, the generator activates feature sign augmentation with probability \(0.5\) per table. When activated, it draws one independent uniform sign \(a_j\in\{-1,+1\}\) per feature and applies \(X_{ij}\leftarrow a_jX_{ij}\) to the entire column. Missing entries remain missing. The v1 replay leaves both augmentations disabled. The controlled training reference enables both, and the augmentation ablations disable them one at a time.

A flipped column reverses its skew and which tail contains large-risk values. This augmentation probes whether in-context learning can infer feature polarity.

\textbf{Archive replay.} The full replay recipe draws the number of rows uniformly from the integers 32--576, the feature count uniformly from 5--16, and the nominal class count uniformly from \(\{2,3\}\). Each stored table has its own random stream, initialized with SeedSequence({[}seed, archive\_index{]}). To construct a microbatch, the replay sampler:

\begin{enumerate}
\def\labelenumi{\arabic{enumi}.}
\tightlist
\item
  Chooses uniformly among eligible pairs \((K,b)\), where \(b\in\{16,32,64,128,256,512\}\). A pair is eligible when the archive contains a table with stored class count \(K\) and at least \(b+8\) rows.
\item
  Samples table indices with replacement from the eligible records. It then chooses a common feature width uniformly from 5 through the smallest feature count among the sampled tables.
\item
  Independently permutes the rows and columns of each sampled table. It takes the first \(b+8\) rows and the selected number of columns. The first \(b\) rows form the labeled support, and the next eight form the query set.
\end{enumerate}

The sampler permutes rows independently of their labels, so realized class counts can vary across support and query. The model receives the support labels and predicts the eight query labels. Those query labels are used to compute the loss.

\textbf{On-the-fly sampling.} The controlled trainer samples \(b\), \(d\), and \(K\) uniformly from the same context-budget, feature-count, and class-count sets once per microbatch. It then generates a fresh table of \(b+8\) rows for each item in that microbatch. The first \(b\) generated rows supply the support and the final eight supply the queries. The microbatch dimensions are seeded by {[}training\_seed, step, microbatch, 991{]}. Each table uses a separate seed sequence {[}training\_seed, step, microbatch, item, 747{]}. This procedure applies to the controlled ablations, maternal-prior sweep, and training-duration trajectory.

Replay and online ablations thus differ in their effective widths. Replay chooses a width bounded by the smallest stored table in the microbatch, and online generation draws the width directly. In a narrow freshly generated maternal table, the generator retains the first \(d\) base variables before permutation. Replay can instead subsample columns from a wider table. The class thresholds are computed from the whole synthetic table before sampling support and query rows. In online training with \(b+8\) total rows, this couples the support and query class counts, particularly at small budgets. The three-class thresholds target approximate proportions of 48\%, 34\%, and 18\% before corruption.

\subsection{Validation and provenance}
Checkpoint selection in every reported run used query cross-entropy on separately
seeded synthetic validation tasks. The repository records the training and
validation archive inventories, seeds and hashes for the reported checkpoints.

\end{document}